\documentclass[twocolumn,10pt]{article}

\usepackage[a4paper,tmargin=25.4mm,bmargin=41.3mm,lmargin=18.5mm,rmargin=18.5mm,footnotesep=5mm]{geometry}
\usepackage[round]{natbib}
\usepackage[utf8]{inputenc}
\usepackage[bottom,multiple]{footmisc}
\usepackage[font=small,labelfont=bf]{caption}
\usepackage[most]{tcolorbox}
\usepackage{abstract}
\usepackage{microtype}
\usepackage{inconsolata}
\usepackage{tabularx}
\usepackage{graphicx}
\usepackage{fancyhdr}
\usepackage{emptypage}
\usepackage{ragged2e}
\usepackage{hyperref}
\usepackage{listings}
\usepackage{xcolor}
\usepackage{amsmath}
\usepackage{amsfonts}
\usepackage{mathtools}
\usepackage{indentfirst}
\usepackage{stfloats}
\usepackage{adjustbox}
\usepackage{multirow}
\usepackage{multicol}
\usepackage{xurl}
\usepackage{cancel}
\usepackage{etoolbox}
\usepackage{titlesec}
\usepackage{float}
\usepackage{enumitem}
\usepackage{alltt}
\usepackage{fvextra}
\usepackage{upquote}
\titleformat{\section}
  {\normalfont\large\bfseries}
  {\thesection}{1em}{}
\titleformat{\subsection}
  {\normalfont\fontsize{11}{13.2}\bfseries\selectfont}
  {\thesubsection}{1em}{}
\titleformat{\subsubsection}
  {\normalfont\normalsize\bfseries}
  {\thesubsubsection}{1em}{}
\titleformat{\paragraph}[runin]
  {\normalfont\normalsize\bfseries}
  {\theparagraph}{1em}{}

\titlespacing*{\section}
  {0pt}{1.5em}{1em}
\titlespacing*{\subsection}
  {0pt}{1.25em}{0.75em}
\titlespacing*{\subsubsection}
  {0pt}{1em}{0.5em}
\titlespacing*{\paragraph}
  {0pt}{0.75em}{0.75em}

\AtBeginEnvironment{thebibliography}{%
  
}

\definecolor{darkgray}{HTML}{505050}
\definecolor{mediumgray}{HTML}{A5A5A5}
\definecolor{lightgray}{HTML}{FAFAFA}
\definecolor{blackred}{HTML}{40000F}
\definecolor{darkred}{HTML}{B41432}
\definecolor{mediumred}{HTML}{D2283C}
\definecolor{lightred}{HTML}{F091A0}
\definecolor{mediumblue}{HTML}{E6F0FF}
\definecolor{lightblue}{HTML}{EEF5FF}
\definecolor{mediumgreen}{HTML}{EBFDFF}
\definecolor{lightgreen}{HTML}{F4FEFF}

\newcommand{\repfont}{\mathsf}
\newcommand{\rep}[1]{\ensuremath{\textcolor{blackred}{#1}}}

\hypersetup{ 
    colorlinks=true,
    linkcolor=black,
    filecolor=black,
    citecolor=darkred,
    urlcolor=mediumred,
}

\lstdefinelanguage{pseudocode}{
    morecomment=[l]//,
    morestring=[b][]{\"},
    morestring=[b][]{\'},
    morekeywords={
        INPUT, OUTPUT,
        PROCEDURE, FUNCTION,
        return,
        if, then, else, elif, switch, case, default,
        while, for, in, of, do, continue, break,
        not, or, and,
        true, false,
        pass,
        error
    }
}
\lstdefinestyle{inlinecode}{
    numbers=none,
    breaklines=true,
    basicstyle=\ttfamily\bfseries\color{black},
    keywordstyle=\ttfamily\bfseries\color{black},
    identifierstyle=\ttfamily\bfseries\color{black},
    stringstyle=\ttfamily\bfseries\color{black},
    commentstyle=\ttfamily\bfseries\color{black}
}

\newtcolorbox{llminput}[1][]{
    breakable,
    sharp corners,
    top=0.5em,
    bottom=0.5em,
    left=0.75em,
    right=0.75em,
    toptitle=0.25em,
    bottomtitle=0.25em,
    boxrule=0pt,
    width=\linewidth,
    fonttitle=\scriptsize,
    fontupper=\ttfamily\scriptsize,
    coltitle=black,
    colback=lightblue,
    colframe=mediumblue,
    title=\textbf{MODEL INPUT},
    #1
}

\fvset{breaklines=true, breakanywhere=true, breaksymbolleft={}, fontsize=\scriptsize}

\newcommand{\figref}[1]{\textbf{\hyperref[#1]{Figure~\ref{#1}}}}
\newcommand{\lstref}[1]{\textbf{\hyperref[#1]{Listing~\ref{#1}}}}
\newcommand{\tabref}[1]{\textbf{\hyperref[#1]{Table~\ref{#1}}}}
\newcommand{\attref}[1]{\textbf{\hyperref[#1]{Attachment~\ref*{#1}}}}

\renewcommand{\cite}[1]{\citep{#1}}
\title{Beyond Markup: Interactivity-Aware DOM Filtering for LLM-Based Web Agents}

\def\institution{Surfly BV}
\def\authorssubline{Schiepanski and Shulitski, 2026}

\author{Thassilo M. Schiepanski}
\def\authorcontact{thassilo@surfly.com}
\def\authorTWO{Yauhen Shulitski}
\def\authorcontactTWO{yauhen@surfly.com}

\makeatletter
\renewcommand*{\maketitle}{
    \renewcommand*\footnoterule{}
    \renewcommand{\headrulewidth}{0pt}
    \lhead{}\chead{\footnotesize\textcolor{darkgray}{\@title}}\rhead{}
    \lfoot{\scriptsize\textcolor{gray}{\authorssubline}}\cfoot{}\rfoot{\thepage}

    \onecolumn
    \thispagestyle{plain}
    \pagestyle{fancy}
    \fancypagestyle{plain}{
        \fancyhf{}
        \rfoot{\thepage}
    }

    \begin{adjustbox}{minipage=0.85\textwidth,center}
        \begin{center}
            \baselineskip=23pt
            {\LARGE\textbf{\@title}}\\
        \end{center}
    \end{adjustbox}
    \vspace{1.75em}

    \begin{adjustbox}{minipage=0.7\textwidth,center}
        \centering
        \begin{tabular}{@{}c@{\hspace{3em}}c@{}}
            \begin{tabular}{@{}c@{}}
                {\normalsize\@author} \\[0.15em]
                {\normalsize\authorcontact}
            \end{tabular}
            &
            \begin{tabular}{@{}c@{}}
                {\normalsize\authorTWO} \\[0.15em]
                {\normalsize\authorcontactTWO}
            \end{tabular}
        \end{tabular}
        \par\vspace{1.5em}

        \begin{centering}
            {\small\institution\par}
        \end{centering}
        \vspace{1.5em}

        \begin{centering}
            {\url{https://github.com/webfuse-com/IxDOM}\par}
        \end{centering}
        \vspace{-1.5em}

        \renewcommand*\abstractname{}
        \setlength{\absleftindent}{0mm}
        \setlength{\absrightindent}{0mm}
        \begin{abstract}
            \normalsize
            Web agents based on large language models (LLMs) commonly perceive user interfaces (UIs) through Document Object Model (DOM) snapshots, which enable agent task success rates comparable to those achieved with screenshots. Unlike the rendered UI, however, the DOM also encodes elements that a user cannot perceive or interact with, such as hidden modals or disabled controls. As LLMs are sensitive to irrelevant context, such elements might add noise, whilst certainly inflating snapshot size and, consequently, token costs and latency.

We define a precondition-based notion of DOM element interactivity and enumerate 13 features that disjunctively classify an element as non-interactive and, for a subset, as non-perceivable. We evaluate accordingly filtered DOM snapshots with a web agent on 42 WebArena tasks (${\sim}3.4$ snapshots per run) across three LLMs. Pooled across LLMs, interactivity- and perceivability-filtered snapshots attain a success rate of 60.3\%, compared with 57.1\% for an unfiltered baseline (cluster-adjusted McNemar, $p = 0.29$ and $p = 0.25$), whilst the mean snapshot is 56\% and 54\% smaller; one-sided 95\% bounds exclude a deficit beyond 1.7 and 1.3\%pt, respectively. Filtered snapshots tend to yield more stable trajectories across repeated runs. We position our filter as a preprocessing technique for DOM-based snapshots rather than a standalone representation.
        \end{abstract}
    \end{adjustbox}
}
\makeatother

\begin{document}
    \pagenumbering{arabic}

    \onecolumn
    \maketitle

    \vspace{0.975em}
    \begin{figure}[!ht]
        \centering
        \includegraphics[width=0.7\textwidth]{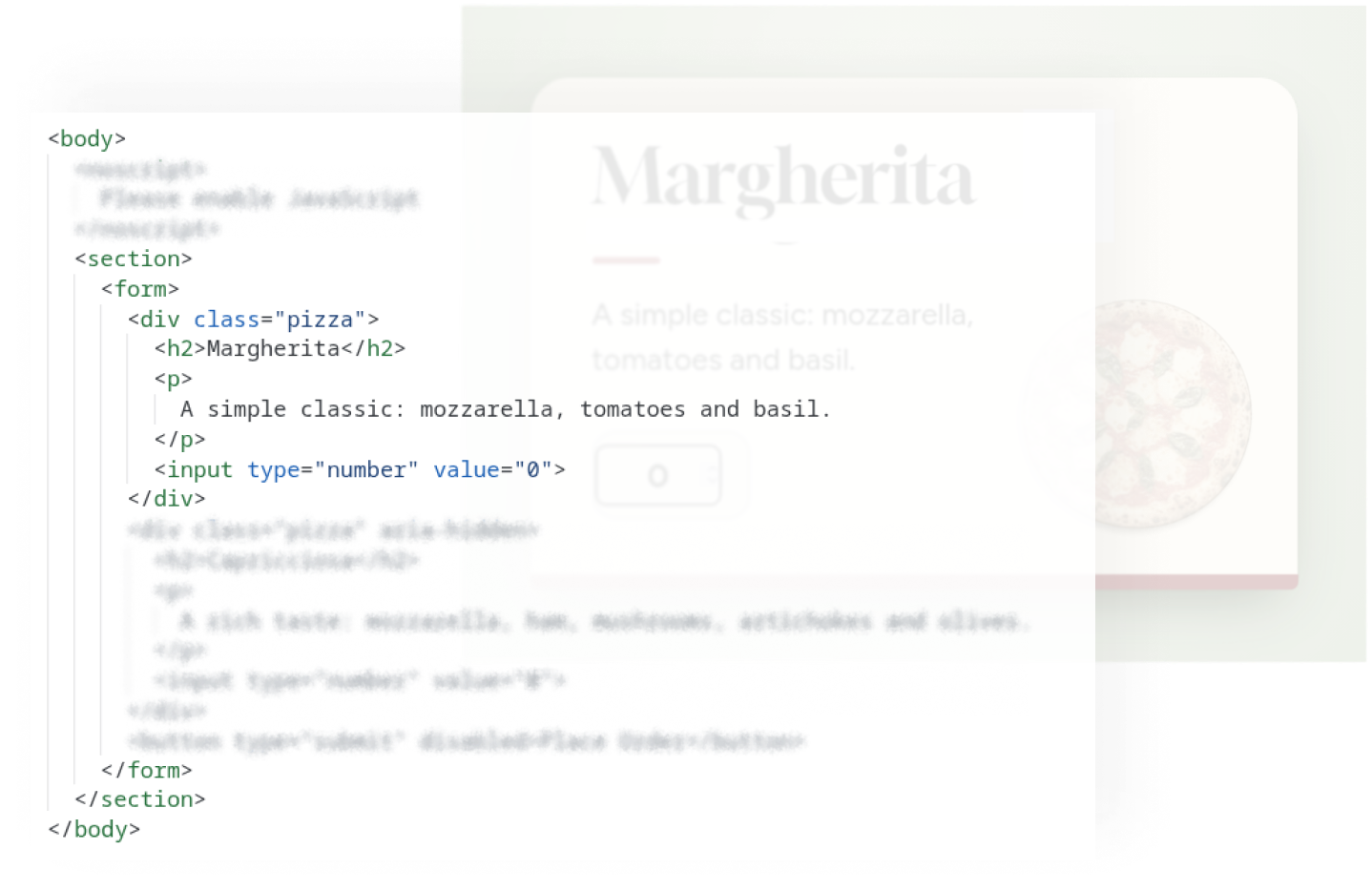}
        \label{fig:0-1}
    \end{figure}

    \twocolumn
    \section{Introduction}

Web agents based on large language models (LLMs) perceive application state in serialised form, known as a snapshot. Document Object Model (DOM) snapshots, which encode application state as HTML, have been shown to enable LLMs to solve web-based tasks with success rates comparable to those achieved with graphical user interface (GUI) snapshots, i.e., screenshots~\cite{ShenJain2024, SchiepanskiPiel2025}. By design, the DOM is the authoritative representation of the user interface (UI)~\cite{WHATWG_0}: most UI content maps back to the DOM (e.g., rendered text to a text node). The converse does not generally hold: the DOM often contains information not reflected in the UI, such as a hidden modal~\cite{AtkinsEtemad2023}.

\subsection{Problem}

The GUI presents only a subset of the DOM. GUI exposure is a precondition for interactivity. Neither perceivability nor interactivity has a normative DOM representation; both must instead be inferred from declarative features (HTML-explicit state) and derived features (render-implicit state). Irrelevant context degrades LLM response quality and inflates input size~\cite{ShiChen2023, ChatziveroglouYun2025, LeeJo2026}. Filtered for perceivable or interactive elements, a DOM snapshot can mirror a GUI snapshot. Beyond a potential effect on agent success, such filtered snapshots promise a notable reduction in input size.

\subsection{Contributions}

First, as existing notions of interactivity prove underspecified at the element level~\cite{DiggsNurthen2023, Playwright_0}, we enumerate 13 declarative and derived features, grounded in web standards and UI rendering effects, each of which classifies a DOM element as non-interactive; a subset more strictly classifies it as non-perceivable. Second, we evaluate the resulting filtered DOM snapshots on 42 \textit{WebArena} tasks~\cite{ZhouXu2024} (about 3.4 snapshots per run) using a snapshot-agnostic LLM-based web agent. Pooled across three lightweight LLMs, interactivity- and perceivability-filtered DOM snapshots both attain an agent success rate of 60.3\% against 57.1\% for unfiltered snapshots, whilst mean snapshot size is reduced by 56\% and 54\%; one-sided 95\% bounds exclude deficits beyond 1.7 and 1.3\%pt, respectively. Interactivity filtering on declarative features alone accounts for only about half of its size reduction. With the best-performing LLM, filtered snapshots tend to yield more stable agent trajectories across repeated runs.
\section{Approach}

\begingroup
\def\arraystretch{1.4}
\begin{table*}[!t]
    \footnotesize
    \centering
    \setlength{\tabcolsep}{4pt}
    \begin{tabularx}{\textwidth}{>{\ttfamily}l@{\hspace{3pt}}l l >{\raggedright\arraybackslash}X c c}
        \hline
        \multicolumn{2}{l}{\textbf{Feature}} & \textbf{Class} & \textbf{Description} & \textbf{Set} & \textbf{Cascading} \\
        \hline
        F1:  & ariaHidden & Declarative & Element is declared hidden from assistive technologies. & $F_I$ & Yes \\
        F2:  & ariaDisabled & & Element is declared disabled to assistive technologies. & $F_I$ & Yes\textsuperscript{c} \\
        F3:  & hidden & & Element is declared not relevant. & $F_P$ & Yes \\
        F4:  & disabled & & Element is declared or inherits a disabled state. & $F_I$ & Yes\textsuperscript{d} \\
        F5:  & inert & & Element is declared inert. & $F_I$ & Yes \\
        \hline
        F6:  & clipped & Derived & Element is entirely cut off by a clipping ancestor or the document bounds. & $F_P$ & No \\
        F7:  & occluded & & Element is entirely covered by elements other than its descendants.\textsuperscript{a} & $F_P$ & No \\
        F8:  & collapsed & & Element has zero area and either clips its overflow or renders no content. & $F_P$ & No \\
        F9:  & modalBlocked & & Element lies outside the topmost open modal dialog. & $F_I$ & No \\
        F10: & unclickable & & Element does not receive pointer events.\textsuperscript{b} & $F_I$ & No \\
        F11: & transparent & & Element is fully transparent. & $F_P$ & Yes\textsuperscript{e} \\
        F12: & unrendered & & Element and its subtree generate no rendering boxes. & $F_P$ & Yes \\
        F13: & invisible & & Element occupies layout space but is not painted. & $F_P$ & No \\
        \hline
    \end{tabularx}
    {\par\smallskip\raggedright\footnotesize
    \textsuperscript{a}\,Ignoring coverage by the enclosing control or its label.
    \textsuperscript{b}\,Unless within a control receiving pointer events.
    \textsuperscript{c}\,Except non-focusable descendants.
    \textsuperscript{d}\,Except the caption and non-control descendants of a disabled group.
    \textsuperscript{e}\,Except top-layer descendants.\par}
    \caption{Features ruling out interactivity ($F_I$) and, for a subset, perceivability ($F_P \subset F_I$). Each feature is listed under its most specific set. Cascading features propagate to an element's subtree. Declarative features are explicit in the HTML serialisation of the DOM; derived features are computed at render time.}
    \label{tab:2-1}
\end{table*}
\endgroup

Existing notions of interactivity are underspecified at the UI element level~\cite{WHATWG_0, DiggsNurthen2023, Playwright_0}, particularly when the evaluation of features is confined to the client application scope. We define interactivity hierarchically in terms of an element's application state as a precondition for responsivity: an element is (visually) \emph{perceivable} if it is exposed to the user through the GUI ($F_P$). A perceivable element is further \emph{interactive} if it is not excluded from user input ($F_I$). We restrict interactivity to visually perceivable elements, as web agents commonly act on the GUI~\cite{HeYao2024, AbuelsaadAkkil2024, GurFuruta2024}, and automation frameworks refuse input to non-visible elements~\cite{Playwright_0, StewartBurns2026}.

\subsection{Non-Interactivity Features}

\tabref{tab:2-1} enumerates the 13 \emph{non-interactivity} features we identify under our definition. A subset of these constitutes \emph{non-perceivability} features ($F_P$). By source, features are either \emph{declarative} (\texttt{F1}--\texttt{F5}), i.e., explicit in the HTML serialisation of the DOM, or \emph{derived} (\texttt{F6}--\texttt{F13}), i.e., computed at render time; dynamic behaviour, such as attached event listeners, cannot be enumerated through standard client-side APIs and is thus out of scope. Features are further classified into \emph{cascading} ($F_C$) and \emph{non-cascading} ($F_{NC}$). Cascading non-interactivity propagates to an element's subtree. For instance, all descendants of an unrendered element (\texttt{F12}) are themselves non-perceivable. By contrast, non-cascading non-interactivity can be overridden by descendants: a child stacked above an overlay remains visible, even though its parent is entirely occluded (\texttt{F7}). Non-geometric features each correspond to a mechanism defined in web standards~\cite{WHATWG_0, WHATWG_1, W3C_0, W3C_1, W3C_2, DiggsNurthen2023}; geometric features (\texttt{F6}--\texttt{F8}), which depend on layout geometry, are instead evaluated heuristically against explicit criteria, akin to the actionability checks of browser automation frameworks~\cite{Playwright_0}. An element is non-interactive if and only if it exhibits at least one non-interactivity feature or an ancestor exhibits at least one cascading non-interactivity feature:

{\setlength{\abovedisplayskip}{0.575em}\setlength{\belowdisplayskip}{0.85em}%
\begin{equation*}
  \neg \text{Interactive}(e) \Leftrightarrow
  \bigvee_{f \in F_I} f(e)\ \lor
  \bigvee_{\substack{f \in F_C \\ e_a \in \mathrm{Ancestors}(e)}} f(e_a)\text{,}
\end{equation*}}
where $e$ denotes a DOM element, $\mathrm{Ancestors}(e)$ the set of all its ancestor elements, and each feature $f$ a Boolean predicate over elements. Non-perceivability is defined analogously over $F_P$.

\subsection{Non-Interactivity Filtering}

\begin{lstlisting}[caption={Interactivity filtering. $\bot$ denotes a pruned subtree. Perceivability filtering works analogously with non-perceivability features. The complexity bound assumes constant-time feature evaluation; occlusion evaluation based on hit-testing scales with element area.},
label={lst:2-1},
language=pseudocode,
mathescape]
INPUT: $e \in \mathrm{DOM}$, $F_C$, $F_{NC}$
OUTPUT: $e \in \mathrm{DOM} \cup \{\bot\}$
PROCEDURE Filter$(e) \in \mathcal{O}(|\mathrm{DOM}| \cdot |F_I|)$:
  for $f$ of $F_C$:
    if $f(e)$: return $\bot$
  $\mathit{pruned} \leftarrow \emptyset$
  for $\mathit{child}$ of $\mathrm{Children}(e)$:
    if $\mathrm{Filter}(\mathit{child}) = \bot$:
      $\mathit{pruned} \leftarrow \mathit{pruned} \cup \{\mathit{child}\}$
  if $\mathit{pruned} = \mathrm{Children}(e)$:
    for $f$ of $F_{NC}$:
      if $f(e)$: return $\bot$
  $\mathrm{Children}(e) \leftarrow \mathrm{Children}(e) \setminus \mathit{pruned}$
  return $e$
\end{lstlisting}

The interactivity-filtered (perceivability-filtered) DOM is obtained by pruning every subtree that contains no interactive (perceivable) element. Consequently, non-interactive (non-perceivable) ancestors of interactive (perceivable) elements are retained, so that the filtered DOM is a rooted subtree of the original DOM.

\begin{figure*}[!t]
    \centering
    \includegraphics[width=\textwidth]{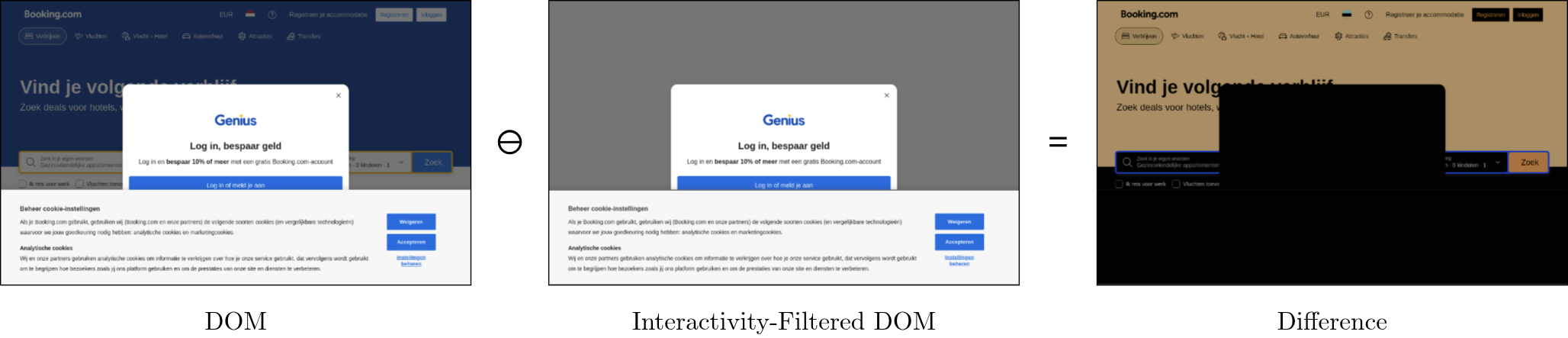}
    \caption{Viewport-scoped screenshots of the GUI rendered from the original DOM (left) and from the interactivity-filtered DOM (centre) of \textit{booking.com}, and their pixel-based difference (right; black indicates identical pixels).}
    \label{fig:2-1}
\end{figure*}

The distinction between cascading and non-cascading features enables a single depth-first traversal. Cascading features are evaluated top-down: an element exhibiting one is pruned with its subtree, so its descendants need not be evaluated. Non-cascading features are evaluated bottom-up, once all children of an element have been filtered: an element is pruned only if none of its children is retained and it exhibits a non-cascading feature; otherwise, it is retained, either as interactive (perceivable) itself or as an ancestor of retained elements. \lstref{lst:2-1} presents this procedure in pseudocode. \figref{fig:2-1} illustrates its effect on a real-world web application's GUI.

\section{Evaluation}

\newcommand{\dom}{\rep{\repfont{DOM}}}
\newcommand{\domfP}{\rep{\repfont{DOM}_{\repfont{fP}}}}
\newcommand{\domfI}{\rep{\repfont{DOM}_{\repfont{fI}}}}
\newcommand{\domfID}{\rep{\repfont{DOM}_{\repfont{fI}}^{\repfont{D}}}}

It remains open whether perceivability or interactivity filtering of the DOM affects snapshot utility for LLM-based web agents. Non-interactive yet perceivable elements may facilitate solving a task: a disabled submit button may signal an unmet form condition. Even non-perceivable elements may do so: a hidden modal may reveal a subsequent dialog. We therefore investigate three research questions:

\begin{enumerate}[label=\textbf{{\footnotesize•} RQ~\arabic*.}, leftmargin=*, labelindent=.25em, align=left, widest=3]
    \item How do perceivability and interactivity filtering change web agent success rates?
    \item How much do perceivability and interactivity filtering reduce DOM snapshot size?
    \item How do perceivability and interactivity filtering change the stability of agent trajectories across repeated runs?
\end{enumerate}

\subsection{Experimental Setup}

\paragraph{\mbox{Environment.}} As derived features rely on rendering information, our evaluation is constrained to a live web application environment. We deploy WebArena~\cite{ZhouXu2024}, six replicas of real-world web applications with a fixed initial state for reproducibility, via \textit{WebArena-Verified}~\cite{ElHattamiThakkar2025}. We exclude tasks that (1) run on the map site, as the rendered map is graphics-based and its content hence not represented in the DOM; (2) are not evaluated programmatically on the agent response or application state, as LLM-based judging is non-deterministic; and (3) share a start URL with a task of lower ID, as near-identical start pages would over-represent individual page designs. This yields 42 tasks on distinct start pages, listed in \attref{att:a}.

\paragraph{\mbox{Agent.}} We adapt a generalist web agent from \citet{SchiepanskiPiel2025} (LLM $\times$ snapshot $\times$ system prompt). It iteratively receives a snapshot and a trace of prior actions and suggests the next input actions to progress a given task. \attref{att:b} records the exact system prompt used in our experiments. We use three different agent LLMs to account for model effects: \textit{Claude Haiku 5.5} (Anthropic)~\cite{Anthropic_0}, \textit{GLM 5.3 Flash} (Z.ai)~\cite{Z.ai_0}, and \textit{Gemini 3.8 Flash} (Google)~\cite{Google_0}.\footnote{To reduce sampling variance, we set model temperature to $0$, and use default settings otherwise.} Each model is a lightweight alternative to a frontier model, positioned by its vendor as suited to agentic use. Effects that hold across all three LLMs are less likely to stem from model-specific idiosyncrasies~\cite{SunYin2025}.

\paragraph{\mbox{Snapshot Representations.}} Unfiltered DOM snapshots (\dom{}) serve as the baseline against which we evaluate perceivability-filtered (\domfP{}) and interactivity-filtered (\domfI{}) DOM snapshots, and snapshots interactivity-filtered on declarative features only, which do not require rendering (\domfID{}; \texttt{F1}--\texttt{F5}).\footnote{Comment nodes and redundant whitespace are removed from all snapshot representations.} The snapshot representation constitutes the independent variable under investigation. Other text-based snapshot representations (e.g., the accessibility tree) derive from the DOM, so either filter can precede them as a preprocessing step.

\paragraph{\mbox{Metrics.}} We measure the downstream effect of perceivability and interactivity filtering on agent task success as a proxy for snapshot utility. We reduce variance by aggregating three runs per task, snapshot representation, and LLM (binary outcomes by majority, numerical outcomes by average). Task success also reflects factors beyond snapshot utility, e.g., the agent's reasoning; we accept this limitation, as isolating snapshot utility would require human-annotated ground-truth trajectories. We measure trajectory stability as the share of tasks for which all three runs yield an identical action sequence, i.e., identical action types, targets, and input values at every step. Per LLM, paired task outcomes are compared using exact McNemar tests~\cite{McNemar1947}, with 95\% confidence intervals and one-sided 95\% bounds computed as Newcombe's hybrid score intervals~\cite{Newcombe1998, Wilson1927}. Pooled across LLMs, pairs share tasks and are thus not fully independent; we therefore account for clustering by task using cluster-adjusted McNemar tests~\cite{DurkalskiPalesch2003}, and Wald intervals and bounds based on task-level cluster-robust standard errors. Sizes are reported in estimated LLM input tokens.\footnote{We estimate LLM input tokens (T) from serialised byte size (B) as $\text{T} \approx \frac{\text{B}}{4}$~\cite{OpenAI_0}, approximating one character as one byte, which holds for predominantly ASCII-encoded HTML. Relative size reductions are independent of this constant.} As solution trajectories may vary between representations, LLMs, and runs, individual snapshots are not directly comparable; the reduction in mean snapshot size indicates per-step cost differences.

\subsection{Experimental Results}

\begin{figure*}[!t]
    \centering
    \includegraphics[width=\textwidth]{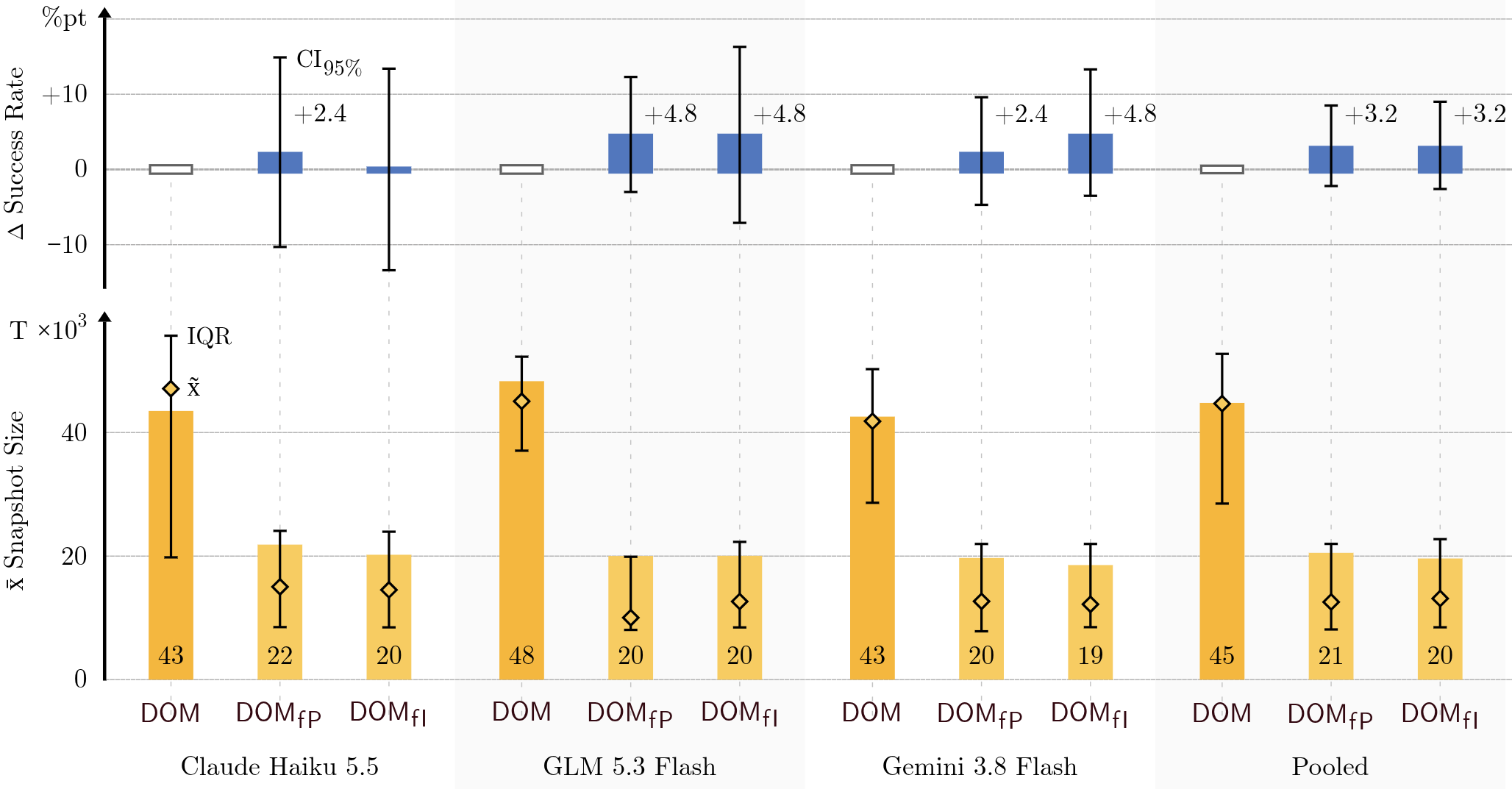}
    \caption{Agent success rate difference from the unfiltered baseline (\dom{}) in percentage points (top) and snapshot size in estimated LLM input tokens~\cite{OpenAI_0} (bottom) for perceivability-filtered (\domfP{}) and interactivity-filtered (\domfI{}) DOM snapshots, per LLM ($n = 42$ tasks) and pooled ($n = 126$). Top: error bars indicate paired 95\% confidence intervals (Newcombe hybrid score~\cite{Newcombe1998} per LLM; cluster-robust Wald pooled); pooled one-sided 95\% lower bounds are $-1.3$ and $-1.7$\%pt, respectively. Bottom: bars indicate means of per-task mean snapshot sizes, error bars the interquartile range, and diamonds the median.}
    \label{fig:3-1}
\end{figure*}

\bgroup
\def\arraystretch{1.4}
\begin{table*}[!t]\footnotesize
    \centering
    \begin{tabular*}{\textwidth}{@{\extracolsep{\fill}}ll *{7}{r}}
        \hline
        & & & \multicolumn{2}{c}{\textbf{Success}} & \multicolumn{4}{c}{\textbf{Size} \scriptsize (T $\times 10^3$)} \\
        \textbf{LLM} & \textbf{Representation} & \multicolumn{1}{r|}{Steps} & \% (\#) & \multicolumn{1}{r|}{$\Delta$CI$_{95\%}$ \scriptsize (\%pt)} & $\overline{X}$ & $\Delta\overline{X}$ \scriptsize (\%) & $\tilde{X}$ & IQR \\
        \hline
        \hline
        \multirow{3}{*}{Claude Haiku 5.5} & \dom{} \scriptsize (Baseline) & 3.28 & 52.4 \scriptsize (22) & -- & 43.49 & -- & 47.08 & \scriptsize [19.80, 55.67] \\
        & \domfP{} & 3.33 & 54.8 \scriptsize (23) & \scriptsize [$-$10.3, 14.9] & 21.86 & $-49.7$ & 15.04 & \scriptsize [\phantom{0}8.51, 24.08] \\
        & \domfI{} & 3.25 & 52.4 \scriptsize (22) & \scriptsize [$-$13.4, 13.4] & \textbf{20.22} & $-53.5$ & \textbf{14.52} & \scriptsize [\phantom{0}8.47, 23.95] \\
        \hline
        \multirow{3}{*}{GLM 5.3 Flash} & \dom{} \scriptsize (Baseline) & 2.67 & 50.0 \scriptsize (21) & -- & 48.31 & -- & 45.08 & \scriptsize [37.06, 52.27] \\
        & \domfP{} & 2.52 & 54.8 \scriptsize (23) & \scriptsize [$-$\phantom{0}3.0, 12.3] & \textbf{20.02} & $-58.6$ & \textbf{10.04} & \scriptsize [\phantom{0}8.06, 19.89] \\
        & \domfI{} & 2.75 & 54.8 \scriptsize (23) & \scriptsize [$-$\phantom{0}7.1, 16.3] & 20.05 & $-58.5$ & 12.65 & \scriptsize [\phantom{0}8.46, 22.30] \\
        \hline
        \multirow{4}{*}{Gemini 3.8 Flash} & \dom{} \scriptsize (Baseline) & 3.87 & 69.0 \scriptsize (29) & -- & 42.57 & -- & 41.79 & \scriptsize [28.63, 50.26] \\
        & \domfP{} & 4.13 & 71.4 \scriptsize (30) & \scriptsize [$-$\phantom{0}4.7, \phantom{0}9.6] & 19.70 & $-53.7$ & 12.65 & \scriptsize [\phantom{0}7.83, 21.97] \\
        & \domfI{} & 4.55 & 73.8 \scriptsize (31) & \scriptsize [$-$\phantom{0}3.5, 13.3] & \textbf{18.55} & $-56.4$ & \textbf{12.19} & \scriptsize [\phantom{0}8.50, 21.97] \\
        & \domfID{} & 4.04 & 71.4 \scriptsize (30) & \scriptsize [$-$\phantom{0}7.1, 11.9] & 31.07 & $-27.0$ & 21.77 & \scriptsize [14.77, 31.96] \\
        \hline
        \hline
        \multirow{3}{*}{Pooled} & \dom{} \scriptsize (Baseline) & 3.28 & 57.1 \scriptsize (72) & -- & 44.79 & -- & 44.65 & \scriptsize [28.50, 52.73] \\
        & \domfP{} & 3.33 & 60.3 \scriptsize (76) & \scriptsize [$-$\phantom{0}2.2, \phantom{0}8.5] & 20.53 & $-54.2$ & \textbf{12.58} & \scriptsize [\phantom{0}8.13, 21.98] \\
        & \domfI{} & 3.52 & 60.3 \scriptsize (76) & \scriptsize [$-$\phantom{0}2.6, \phantom{0}9.0] & \textbf{19.61} & $-56.2$ & 13.12 & \scriptsize [\phantom{0}8.48, 22.74] \\
        \hline
    \end{tabular*}
    \caption{Agent evaluation results over 42 tasks across three LLMs (126 pooled), aggregated across three runs (binary outcomes by majority, numerical outcomes by average), using unfiltered (\dom{}, baseline), perceivability-filtered (\domfP{}), and interactivity-filtered (\domfI{}) DOM snapshots. \domfID{} restricts interactivity filtering to declarative features. Steps denotes the mean number of snapshots per run; $\Delta$CI$_{95\%}$ the 95\% confidence interval for the paired success rate difference from the baseline (Newcombe hybrid score per LLM; cluster-robust Wald pooled). Sizes are per-task means in estimated LLM input tokens (T): mean ($\overline{X}$), its relative change from the baseline ($\Delta\overline{X}$), median ($\tilde{X}$), and interquartile range (IQR).}
    \label{tab:3-1}
\end{table*}
\egroup

\paragraph{\mbox{RQ~1: Success.}} Pooled across LLMs, \domfP{} and \domfI{} both achieve a success rate of 60.3\% (76/126), compared with 57.1\% (72/126) for \dom{}. Neither difference is significant when accounting for clustering by task (\domfP{}: $+3.2$\%pt, 95\% CI $-2.2$ to $+8.5$\%pt, cluster-adjusted McNemar~\cite{DurkalskiPalesch2003} $p = 0.25$; \domfI{}: $+3.2$\%pt, 95\% CI $-2.6$ to $+9.0$\%pt, $p = 0.29$); one-sided 95\% bounds exclude deficits greater than 1.3 and 1.7\%pt, respectively.\footnote{Design effects are 1.21 and 0.88, i.e., outcome differences are only weakly correlated within tasks. Ignoring clustering yields consistent results: exact McNemar $p = 0.34$ and $0.45$; Newcombe hybrid score intervals $-1.9$ to $+8.2$ and $-3.2$ to $+9.5$\%pt; one-sided bounds 1.1 and 2.2\%pt.} No LLM shows a deficit with \domfP{} or \domfI{}.\footnote{Per-LLM exact McNemar tests (Claude Haiku 5.5, GLM 5.3 Flash, Gemini 3.8 Flash): \domfP{}, $p = 1.00$, $0.50$, $1.00$; \domfI{}, $p = 1.00$, $0.69$, $0.50$.} Only 10 (\domfP{}) and 16 (\domfI{}) of 126 paired outcomes differ from \dom{}, of which 7 and 10, respectively, favour the filtered snapshots.

\paragraph{\mbox{RQ~2: Size.}} \domfP{} and \domfI{} reduce the mean snapshot size from an estimated $44.8 \times 10^3$ (\dom{}; 1,240 snapshots) to $20.5 \times 10^3$ (1,259) and $19.6 \times 10^3$ (1,331) LLM input tokens, i.e., by 54.2\% and 56.2\%, respectively, pooled over per-task means (49.7--58.6\% and 53.5--58.5\% per LLM). While mean reductions reflect per-step token costs, filtered sizes are right-skewed, so the typical task's snapshots shrink further: median reductions amount to 71.8\% and 70.6\% (68.1--77.7\% and 69.2--71.9\% per LLM). \domfI{} reduces mean size only slightly further than \domfP{}. Snapshot size does not depend on the LLM itself; per-LLM differences arise only from agent trajectories, i.e., the pages visited.\footnote{Context size is a major determinant of LLM processing time~\cite{KruppGeissler2026}, so per-step processing time can be expected to decrease alongside token costs.}

\medskip

Our findings are not specific to a single model: for every LLM, \domfP{} and \domfI{} reduce snapshot size by about half or more without an observed success deficit. \tabref{tab:3-1} and \figref{fig:3-1} compare the representations on success and snapshot size per LLM.

\bgroup
\def\arraystretch{1.4}
\begin{table}[!t]\footnotesize
    \centering
    \setlength{\tabcolsep}{3pt}
    \begin{tabular*}{\columnwidth}{@{\extracolsep{\fill}}l *{3}{r}}
        \hline
        & \multicolumn{2}{c}{\textbf{Tasks}} & \\
        & All & \multicolumn{1}{r |}{Non-trivial} & \\
        & \% (\#/42) & \multicolumn{1}{r |}{\% (\#/33)} & Discordant ($p$) \\
        \hline
        \dom{} & 45.2 \scriptsize (19) & 30.3 \scriptsize (10) & -- \\
        \domfP{} & \textbf{61.9} \scriptsize (26) & \textbf{51.5} \scriptsize (17) & 8\,/\,1 (0.039) \\
        \domfI{} & 52.4 \scriptsize (22) & 39.4 \scriptsize (13) & 3\,/\,0 (0.250) \\
        \hline
    \end{tabular*}
    \caption{Agent task trajectory stability with Gemini 3.8 Flash: share of tasks (\%) with identical action sequences across three runs, for different DOM snapshot representations: unfiltered (\dom{}), perceivability-filtered (\domfP{}), and interactivity-filtered (\domfI{}). The non-trivial set excludes 9 tasks completed with at most one action in every run. Discordant: tasks stable only with the filtered vs.\ only with the unfiltered representation (identical for both task sets, as trivial tasks are stable throughout); unadjusted $p$ from exact McNemar tests.}
    \label{tab:3-2}
\end{table}
\egroup

\paragraph{\mbox{RQ~3: Stability.}} We analyse trajectory stability with Gemini 3.8 Flash, the LLM with the highest success rates and the longest trajectories. \domfP{} and \domfI{} tend to yield more stable trajectories: all three runs coincide for 45.2\% (19/42) of tasks with \dom{}, 61.9\% (26/42) with \domfP{}, and 52.4\% (22/42) with \domfI{}. Excluding 9 trivial tasks (completed with at most one action in every run and stable with every representation), stability amounts to 30.3\% (10/33), 51.5\% (17/33), and 39.4\% (13/33), respectively. The increase is nominally significant for \domfP{} (exact McNemar, $p = 0.039$), but not after Bonferroni correction (adjusted $p = 0.078$)~\cite{Dunn1961}, and not significant for \domfI{} ($p = 0.250$). We thus observe a tendency towards more stable trajectories with filtered snapshots, which remains to be confirmed across LLMs and tasks. \tabref{tab:3-2} lists stability per representation.

\paragraph{\mbox{Ablation Study.}} With Gemini 3.8 Flash, \domfID{} reduces the mean snapshot size by 27.0\% (median: 47.9\%), compared with 56.4\% (70.8\%) for \domfI{}. Success remains comparable at 71.4\% (30/42), compared with 69.0\% for \dom{} and 73.8\% for \domfI{} ($+2.4$\%pt from \dom{}; 95\% CI $-7.1$ to $+11.9$\%pt; exact McNemar, $p = 1.00$). Interactivity filtering on declarative features alone thus achieves about half the mean reduction (two-thirds of the median reduction); the remainder requires rendering. Without rendering, declarative filtering admits cheap, static evaluation.
\section{Related Work}

\paragraph{\mbox{Notions of Interactivity.}} Interactivity proves to be a weakly delineated term with divergent meanings: \citet{Rafaeli1988} treats it as a property of communication processes, \citet{SundarXu2010} as one of media interfaces, and \citet{SullivanViscomi2023} as responsiveness to input. In human-computer interaction, even the notion of interaction remains contested~\cite{HornbaekOulasvirta2017}. \citet{Gaver1991} considers an element to afford an action if the action is possible for the user, perceptibly or not. In HTML terms, an element is interactive content primarily by its type, and inert if excluded from interaction and assistive technologies~\cite{WHATWG_1}; WAI-ARIA specifies an element as interactive if it declares a widget role~\cite{DiggsNurthen2023}. WCAG requires content to be perceivable and operable, rather than classifying elements~\cite{CampbellAdams2024}. \textit{WebDriver} treats an element as interactable with regard to input devices~\cite{StewartBurns2026}; \textit{Playwright} deems an element actionable if it is visible, enabled, stable across rendering frames, and receives events~\cite{Playwright_0}; stability requires observation beyond a single point in time, and event reception checks occlusion at a single geometric point. Our notion rests on element state as exposed through the GUI at a single point in time, irrespective of responsivity and element type -- declared semantics often misrepresent actual behaviour~\cite{WebAIM2026}.

\noindent\attref{att:c} shows an Euler diagram of element-level interactivity notions.

\paragraph{\mbox{DOM Snapshots.}} LLM input reduction lowers request costs and can improve response quality~\cite{ShiChen2023, LiuLin2024}. Existing approaches fall into four groups. Generic prompt compression removes tokens judged uninformative by a scoring model~\cite{LiDong2023, JiangWu2023}; applied to HTML, it ignores the semantics the markup itself declares. Learned, task-conditioned selection ranks elements or snippets by relevance to the task and retains only top-ranked ones~\cite{GurFuruta2024, DengGu2023, LuKasner2024}. Heuristic reduction retains element types according to a task-dependent view~\cite{AbuelsaadAkkil2024} or downsamples the DOM~\cite{SchiepanskiPiel2025}. The accessibility tree, which is used as the default snapshot representation in WebArena~\cite{ZhouXu2024}, is a natively reduced representation derived from the DOM~\cite{DiggsNurthen2023}; it depends on declared semantics and thus on authoring quality~\cite{WebAIM2026}, a dependency our approach partially shares. Unlike our filter, the accessibility tree disregards most derived features, e.g., occlusion. Our filter is task-agnostic and outputs a structurally intact DOM restricted to perceivable or interactive subtrees. It complements rather than replaces these approaches as a preprocessing technique.
\section{Conclusion}

Contextual noise degrades LLM responses, and DOM snapshots contain information that is not reflected in the UI. Perceivability filtering of the DOM approximates the GUI; interactivity filtering, the part of it that agents can act on.

\subsection{Contributions}

We enumerate 13 features that classify a DOM element as non-interactive or, more strictly, non-perceivable, as a basis for filtering DOM snapshots for web agents. On 42 WebArena tasks across three lightweight LLMs, the mean size of perceivability- and interactivity-filtered DOM snapshots is roughly half that of unfiltered ones, whilst agent success shows no significant change. With the best-performing LLM, interactivity filtering on declarative features, which require no rendering, achieves only about half the size reduction. Filtered snapshots tend to yield more stable trajectories across repeated runs.

The data and code repository associated with this paper is publicly available at \url{https://github.com/webfuse-com/IxDOM}, mirrored at \url{https://github.com/t-ski/IxDOM}.

\subsection{Limitations}

\paragraph{\mbox{Implementation.}} We implement approximate rather than exact geometric feature evaluation: all geometric features depend on the current viewport and rendering engine, and occlusion checks rely on hit-testing over a discretely sampled grid. We do not evaluate filtering accuracy directly; to our knowledge, no ground-truth dataset of element interactivity from a live web application environment exists. Pruning interactive elements is more critical for web agents than erroneously retaining non-interactive ones: a lost element can render a task unsolvable, whereas a retained non-interactive element merely adds noise. In our evaluation, the absence of an observed success deficit suggests that such losses do not noticeably affect agent success.

\paragraph{\mbox{Evaluation.}} Our task set is constrained by two requirements: a live, self-hosted environment, which few benchmarks provide, and one task per start page, which trades sample size for HTML diversity. Per-LLM intervals are correspondingly wide, and only the pooled comparison yields tight one-sided bounds. Common alternatives proved unsuitable: offline snapshot datasets, e.g., \textit{Mind2Web}~\cite{DengGu2023} or the dataset of \citet{SchiepanskiPiel2025}, record fixed trajectories and permit no faithful re-rendering, which our derived features require; live-website benchmarks, e.g., \textit{Online-Mind2Web}~\cite{XueQi2025}, were largely blocked by web application firewalls in our attempts and rely on LLM-based judges that are sensitive to divergent agent decisions. The 42 pages stem from four web applications and partly share templates, e.g., product pages, thus covering a limited web design space.

    \newpage
    \small
    \hypersetup{urlcolor=black}
    \setlength{\bibsep}{0.5ex}
    \setlength{\bibhang}{1.5em}
    \bibliographystyle{plainnat}
    \bibliography{_references.bib}

    \appendix
    \onecolumn
    \raggedbottom
    \hypersetup{urlcolor=mediumred}
    \lstset{basicstyle=\ttfamily\scriptsize\linespread{1.1}\selectfont}
    \normalsize
    \clearpage
\section{Evaluation Dataset Tasks}
\label{att:a}

\bgroup
\def\arraystretch{1.4}
\begin{table}[H]\scriptsize
    \centering
    \begin{tabularx}{\textwidth}{r l >{\raggedright\arraybackslash}X l}
        \hline
        \textbf{ID} & \textbf{Site} & \textbf{Start URL (path)} & \textbf{Evaluator} \\
        \hline
        0 & Admin & \url{/} & String \\
        21 & Shopping & \url{/6s-wireless-headphones-over-ear-noise-canceling-hi-fi-bass-foldable-stereo-wireless-kid-headsets-earbuds-with-built-in-mic-micro-sd-tf-fm-for-iphone-samsung-ipad-pc-black-gold.html} & String \\
        23 & Shopping & \url{/3-pack-samsung-galaxy-s6-screen-protector-nearpow-tempered-glass-screen-protector-with-9h-hardness-crystal-clear-easy-bubble-free-installation-scratch-resist.html} & String \\
        25 & Shopping & \url{/epson-workforce-wf-3620-wifi-direct-all-in-one-color-inkjet-printer-copier-scanner-amazon-dash-replenishment-ready.html} & String \\
        27 & Reddit & \url{/} & String \\
        44 & GitLab & \url{/} & URL \\
        45 & GitLab & \url{/a11yproject/a11yproject.com} & URL \\
        46 & GitLab & \url{/primer/design} & URL \\
        118 & Shopping & \url{/} & State \\
        163 & Shopping & \url{/ostent-16gb-memory-card-stick-storage-for-sony-ps-vita-psv1000-2000-pch-z081-z161-z321-z641.html} & String \\
        164 & Shopping & \url{/mineralogie-all-natural-lip-gloss-ruby-rose.html} & String \\
        165 & Shopping & \url{/sandgrens-swedish-handmade-wooden-clog-sandal-copenhagen.html} & String \\
        167 & Shopping & \url{/photosmart-plus-b209-clr-inkjetfb-p-s-c-usb-wrls-1.html} & String \\
        341 & GitLab & \url{/root/metaseq} & URL \\
        409 & Reddit & \url{/f/books/59421/friendly-reminder-bookshop-org-exists} & State \\
        410 & Reddit & \url{/f/singularity/69404/this-is-how-chatgpt-sees-itself} & State \\
        431 & Shopping & \url{/tall-pink-taper-candles-4-piece-orange-colored-tapered-candles-gradient-candles-10-6-inches-tall-tie-dye-candle-set-large-dripless-long-burning-candlesticks-two-color-taper-candles-candlesticks.html} (+2) & State \\
        432 & Shopping & \url{/ciclon-energy-drink-regular-24-cans-8-3oz.html} (+1) & State \\
        433 & Shopping & \url{/tazrigo-5pcs-white-dental-resin-brush-pens-dental-shaping-silicone-tooth-tool.html} (+1) & State \\
        434 & Shopping & \url{/3-pairs-ruffle-socks-lace-ankle-socks-for-girls-frilly-socks-women-decorative.html} (+1) & State \\
        435 & Shopping & \url{/35-ft-hdmi-cable-gearit-pro-series-hdmi-cable-35-feet-high-speed-ethernet-4k-resolution-3d-video-and-arc-audio-return-channel-hdmi-cable-white.html} (+1) & State \\
        441 & GitLab & \url{/byteblaze/gimmiethat.space} & State \\
        458 & Admin & \url{/catalog/product/edit/id/1481/} & State \\
        459 & Admin & \url{/catalog/product/edit/id/237/} & State \\
        460 & Admin & \url{/catalog/product/edit/id/418/} & State \\
        461 & Admin & \url{/catalog/product/edit/id/721/} & State \\
        462 & Admin & \url{/catalog/product/edit/id/710/} & State \\
        463 & Admin & \url{/catalog/product/edit/id/996/} & State \\
        516 & Shopping & \url{/elmwood-inn-fine-teas-orange-vanilla-caffeine-free-fruit-infusion-16-ounce-pouch.html} & State \\
        517 & Shopping & \url{/skinit-decal-gaming-skin-compatible-with-xbox-one-s-console-and-controller-bundle-officially-licensed-nfl-baltimore-ravens-design.html} & State \\
        518 & Shopping & \url{/sceptre-e195bd-srr-19-inch-720p-led-tv-true-black-2017.html} & State \\
        519 & Shopping & \url{/iphone-13-pro-max-case-neon-turtle-iphone-13-pro-max-cases-tempered-glass-back-soft-silicone-tpu-shock-protective-case-for-apple-iphone-13-pro-max.html} & State \\
        520 & Shopping & \url{/magnetic-metal-stainless-steel-d-pads-kits-directional-pad-replacement-parts-for-xbox-one-elite-controller-elite-series-2-xbox-one-xbox-one-s-x-controller.html} & State \\
        593 & GitLab & \url{/byteblaze/dotfiles} & URL, State \\
        615 & Reddit & \url{/f/pics} & URL, State \\
        651 & Reddit & \url{/f/pittsburgh/45899/driving-in-pittsburgh-summed-up-by-one-traffic-sign} & URL, State \\
        652 & Reddit & \url{/f/technology/134852/ai-experts-disown-musk-backed-campaign-citing-their-research} & URL, State \\
        669 & GitLab & \url{/byteblaze/solarized-prism-theme} & URL, State \\
        784 & GitLab & \url{/CellularPrivacy/Android-IMSI-Catcher-Detector} & String \\
        786 & GitLab & \url{/vinta/awesome-python} & String \\
        787 & GitLab & \url{/dehenne/awesome-visibility/-/graphs/master} & String \\
        788 & GitLab & \url{/amwhalen/archive-my-tweets/-/tree/github/fork/chtitux/addRssFeed} & String \\
        \hline
    \end{tabularx}
    \caption*{Evaluated WebArena tasks with site, start URL path relative to the site's base URL, and evaluator. (+$n$) denotes $n$ additional start URLs opened in separate tabs; deduplication considers only the first start URL. Evaluators: \emph{String}, either exact or substring match on the agent's answer; \emph{URL}, match on the final URL; \emph{State}, programmatic check of page or application state. Admin denotes the online store's admin back end.}
\end{table}
\egroup
\clearpage
\section{Evaluation System Prompt}
\label{att:b}

\begingroup
\begin{llminput}[notitle]
\begin{Verbatim}
# Identity

You are an AI agent that solves web-based tasks on behalf of a human user.

# Instructions

The user provides you with a web-based task, and serialised state of the web application to solve the task with. A task may be iterative, so it may not be possible to solve the task completely, but only partially with the given state.

Based on the state representation, your goal is to suggest all elements required to interact with in order to solve the task. It is important that the list of elements corresponds to a complete interaction trajectory. High precision when referencing target elements is key in order to be able to reproduce the actions on the respective user interface.

## Input

### Task

The web-based task is denoted with the prefix `TASK:`, e.g., "TASK: Show 4-star hotels in Amsterdam".

### Snapshot

You are provided with HTML, namely a serialised DOM. Elements carry a `data-id` attribute.

# Output

Follow these rules when considering an element for interaction:

- In case there are multiple trajectories to solve the task, rank them in memory according to human-readability and choose the highest ranked alternative
- If there are alternative elements per trajectory which seem to do the same thing, choose the most expressive alternative
- Use only the actions listed in the schema, so never imply any other interaction
- Try not to over-suggest, i.e., suggest only mandatory elements to solve the task with

## Schema

Respond with a JSON object with the ordered actions to be performed, or, once the task is solved, the final answer:

``` ts
{
  actions: Array<{
    description: string;        // Short action description
    action:                     // Input action type
      "click"
      | "select"
      | "type"
      | "keyPress"
      | "switchTab";
    targetID: number | null;    // Action target ID, given as 'data-id' attribute value, e.g., 5 for <button data-id="5">
                                // (switchTab: tab index; keyPress: null for the focused element)
    data?: string;              // Optional: additional action data (e.g., text to type)
  }>;
  answer: string | null;        // Final answer once the task is solved, otherwise null
}
```

Set `answer` only once the task is solved, with no further actions:

- Information-retrieval tasks: the requested information (e.g., a name, number, or comma-separated list)
- Action-only tasks: `""`, once all actions have been performed
- Unsolvable tasks: `"N/A"`

# Examples

Consider the web-based task "Calculate the sum of 2 and 3.".

<user_query>
TASK: Calculate the sum of 2 and 3.
</user_query>

<user_query>
``` html
<main data-id="2">
  <h1 data-id="3">Calculator</h1>
  <input id="expression" class="field" type="text" placeholder="3 * 4" data-id="4">
  <button id="submit" type="button" data-id="5">Solve</button>
  <div id="result" data-id="6">
    <span data-id="7"></span>
  </div>
```
</user_query>

<assistant_response>
``` json
{
  "actions": [
    {
      "description": "Fill in the mathematical expression to be solved.",
      "action": "type",
      "targetID": 4,
      "data": "2 + 3"
    },
    {
      "description": "Trigger the calculation of the provided mathematical expression.",
      "action": "click",
      "targetID": 5
    }
  ],
  "answer": null
}
```
</assistant_response>
\end{Verbatim}
\end{llminput}

\captionof*{lstlisting}{System prompt used in our evaluation; prior actions are sent along with each user message. Each element in the DOM snapshot carries a unique \texttt{data-id} attribute, which the model uses to target input actions.}
\endgroup
\clearpage
\section{Euler Diagram of Interactivity Notions}
\label{att:c}

\begin{figure}[H]
    \begin{minipage}{0.9\textwidth}
        \centering
        \includegraphics[width=\linewidth]{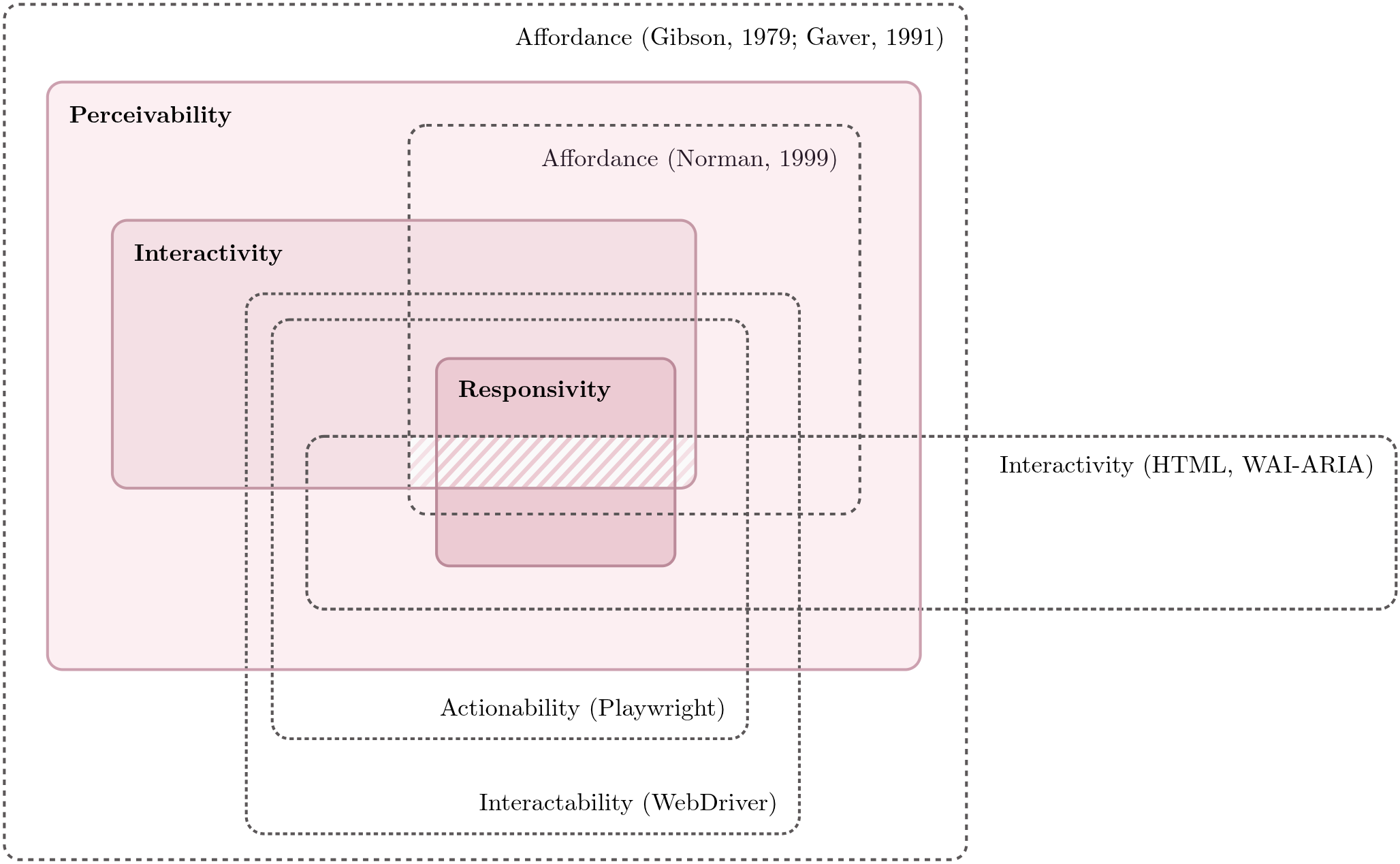}
        \caption*{Euler diagram of notions of interactivity and related concepts over DOM elements; set sizes are illustrative estimates. Foundational accounts of affordance~\cite{Gibson1979, Gaver1991} extend it to non-perceivable elements, whereas (perceived) affordance~\cite{Norman1999} lies within perceivability. Actionability~\cite{Playwright_0} and interactability~\cite{StewartBurns2026} largely require perceivability, but also treat fully transparent elements as visible and test occlusion at a single geometric point; declared interactivity~\cite{WHATWG_1, DiggsNurthen2023} extends to non-perceivable elements and misses undeclared interactive elements. All notions agree where markup, rendering, and behaviour are consistent, e.g., for a visible, enabled button. Our notion bridges markup and rendering as a state-based precondition rather than an evidential condition for responsivity, i.e., input actually eliciting a system response. Both humans and LLM-based web agents judge interactivity heuristically; responsivity can only be established through actual interaction.}    
    \end{minipage}
\end{figure}
\end{document}